\documentclass{article}

\usepackage{graphicx}
\usepackage{booktabs}
\usepackage{hyperref}

\usepackage[preprint]{icml2027}
\hypersetup{pdfsubject={Preprint}}

\makeatletter
\@ifundefined{icml@noticeprintedtrue}{}{\icml@noticeprintedtrue}
\makeatother
\newcommand{\amdemail}[1]{\href{mailto:#1@amd.com}{#1}}

\usepackage{amsmath}
\usepackage{amssymb}
\usepackage{amsthm}
\usepackage{multirow}

\makeatletter
\g@addto@macro\UrlBreaks{\do\/\do-\do\.\do\_\do\?\do\&\do\=\do\#}
\makeatother

\newtheorem{proposition}{Proposition}
\graphicspath{{figures/}}

\icmltitlerunning{MacroFit: Hardware-Efficient Macro Scaling for MXFP4 Quantization}

\begin{document}

\twocolumn[
  \icmltitle{MacroFit: Hardware-Efficient Macro Scaling for MXFP4 Quantization}

  \begin{icmlauthorlist}
    \icmlauthor{Lin Zhao}{}\quad
    \icmlauthor{Haoyang Li}{}\quad
    \icmlauthor{Hang Yang}{}\quad
    \icmlauthor{Wei Luo}{}\par\smallskip
    \icmlauthor{Xinjun Niu}{}\quad
    \icmlauthor{Ke Wang}{}\quad
    \icmlauthor{Spandan Tiwari}{}\quad
    \icmlauthor{Ashish Sirasao}{}\par\smallskip
    Advanced Micro Devices\par\smallskip
    {\fontsize{8}{10}\selectfont\ttfamily
      \{\amdemail{zhao.lin}, \amdemail{haoyang.li}, \amdemail{wei.luo},
      \amdemail{xinjun.niu}, \amdemail{ke.wang}, \amdemail{spandan.tiwari},
      \amdemail{ashish.sirasao}\}@amd.com\par
      \href{mailto:hangyang_pku@163.com}{\detokenize{hangyang_pku@163.com}}\par}
  \end{icmlauthorlist}
  \vskip 0.1in
  \icmlkeywords{quantization, low-precision inference, MXFP4, macro scaling}
]

\begin{abstract}
MXFP4 enables efficient inference with 4-bit weights and
activations (W4A4), but its E8M0 block scales are restricted
to powers of two, limiting scaling flexibility and
quantization accuracy.
Macro Block Scaling (MBS) alleviates this limitation,
but its weight reconstruction objective ignores activation
statistics, while fine-grained scaling incurs additional
inference overhead.
We propose MacroFit, which adopts hardware-efficient
per-row scaling and optimizes the shared macro factor to
minimize weight-induced output error.
This objective uses the dense empirical Hessian of
quantized calibration activations to capture cross-group
interactions among weight quantization errors.
In our main W4A4 evaluation, MacroFit achieves lower
WikiText-2 perplexity and higher mean accuracy across six
downstream tasks than MBS on Qwen3-8B, Gemma-4-12B,
and Qwen3.5-35B-A3B.
When serving Qwen3-8B with vLLM on AMD Instinct MI355X,
MacroFit's output throughput is only 0.44\% lower than
that of MXFP4 round-to-nearest.
\end{abstract}

\section{Introduction}
\label{sec:intro}

Four-bit floating-point formats are well suited for LLM inference,
as they reduce weight and activation memory traffic while enabling
efficient low-precision matrix multiplication.
OCP Microscaling FP4 (MXFP4) represents each
block of 32 E2M1 values with a shared E8M0 scale
\citep{rouhani2023microscaling,ocp2023mx}. Since E8M0 encodes an
exponent without a mantissa, each block scale is restricted to a
power of two. This simplifies hardware design but limits scaling
flexibility. NVFP4, our accuracy reference, uses E4M3 block
scales with three fraction bits for finer scaling \citep{alvarez2025nvfp4}. On Qwen3-8B,
WikiText-2 word perplexity (PPL) is 13.86 with group-32 MXFP4
round-to-nearest (RTN), 12.59 with NVFP4 RTN, and 12.22 in BF16
(\mbox{Tables~\ref{tab:main} and~\ref{tab:g16ref}}).

\begin{figure}[!t]
\centering
\includegraphics[width=\columnwidth]{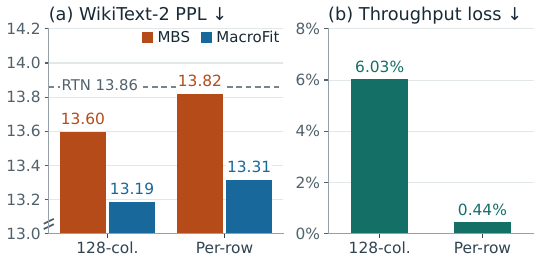}
\caption{Weight-factor sharing on Qwen3-8B (Tables~\ref{tab:weightwidth_main}--\ref{tab:main}).
(a) PPL with one activation factor per token. The vertical axis
starts at 13 and the dashed line marks MXFP4 RTN.
(b) Output throughput loss relative to RTN with vLLM on MI355X.}
\label{fig:tradeoff}
\end{figure}

\paragraph{The scaling granularity trade-off.}
Macro Block Scaling (MBS) increases scaling flexibility by
sharing a higher-precision macro factor across multiple MXFP4 blocks.
For each 128-column weight block,
MBS-Dynamic selects one of 16 uniformly spaced macro factors
to minimize squared weight reconstruction error
\citep{chhugani2026mxfp4}. The sharing granularity affects
both quantization quality and inference efficiency. On
AMD Instinct MI355X, the matrix fused multiply-add
(MFMA) instructions for MXFP4 support E8M0 power-of-two scaling.
Applying a non-power-of-two macro factor requires additional vector
arithmetic. When macro factors vary along the input dimension, the
GEMM kernel must rescale the partial dot product for each segment
that shares a factor before summing the partial results. Sharing
one macro factor across an entire output row allows its reciprocal
to be applied once to the completed dot product in the epilogue.

Figure~\ref{fig:tradeoff} shows the trade-off on Qwen3-8B.
Extending factor sharing from 128 columns to an entire row
brings serving throughput close to MXFP4 RTN on MI355X,
but raises WikiText-2 PPL for MBS.

Per-row sharing limits the search to 16 reconstructions
regardless of row width. This makes it practical to evaluate
how weight errors across MXFP4 groups jointly affect the
output for given input activations.

\paragraph{Lower weight reconstruction error can yield higher output error.}
We propose \textbf{MacroFit}, which selects the factor that
minimizes the squared output error due to weight quantization
for fixed quantized inputs. On Qwen3-8B, switching from
per-row MBS to MacroFit increases normalized weight error
from 1.2389\% to 1.2709\%, yet reduces held-out weight-induced
output error by 39.76\% (based on the values in
Table~\ref{tab:qwen_objectives}).

\paragraph{Modeling cross-group errors under per-row scaling.}
GPTQ uses inverse-Hessian information to compensate for
rounding errors by updating the remaining weights
\citep{frantar2023gptq}. SoScale uses Hessian submatrices
to select MXFP4 block scales \citep{zhao2026soscale}.
We use the Hessian to rank the 16 reconstructions of each
weight row obtained by varying a single shared macro factor.
For candidate $c$, let $\Delta w_r(c)$
denote the difference between the reconstructed and original
weight row after quantizing $cw_r$ and rescaling by $1/c$. Given
quantized calibration inputs $\hat X$, the squared output
error induced by quantizing row $r$ is
\[
\left\|\Delta w_r(c)\hat X^\top\right\|_2^2
=
\Delta w_r(c)H\Delta w_r(c)^\top,
\qquad H=\hat X^\top\hat X.
\]
Here, $H$ is the unnormalized Gram matrix of the quantized
calibration inputs, equivalently the Hessian of half the
weight-induced squared output error with respect to the weight
error. Its diagonal entries measure individual channel energies.
With channels partitioned into MXFP4 groups, its off-diagonal
blocks capture how errors from different groups reinforce or
offset one another at the output. Diagonal and within-group
scoring omit these cross-group terms. When $H=I$, the objective
reduces to squared weight reconstruction error, recovering the
MBS selection criterion.

On Qwen3-8B, with one activation factor per token,
switching from 128-column to per-row weight sharing
increases MBS PPL from 13.60 to 13.82. MacroFit more than
offsets this increase, reducing PPL to 13.31 while
preserving the throughput advantage of per-row scaling
\mbox{(Figure~\ref{fig:tradeoff})}.

\paragraph{Contributions.}
\begin{itemize}
\item We introduce \textbf{MacroFit}, a hardware-efficient
  method for MXFP4 quantization. MacroFit uses a dense
  Hessian computed from quantized calibration activations
  to select a single macro factor per output row, minimizing
  weight-induced output error. This allows the GEMM kernel
  to rescale each dot product once after accumulation.

\item We show that cross-group error cancellation can reduce
  weight-induced output error even when the within-group
  loss increases. By decomposing the dense Hessian objective,
  we derive the condition under which cross-group interactions
  reverse candidate rankings. On Qwen3-8B,
  jointly scoring eight MXFP4 groups at a time reduces
  the sum of squared weight-induced output errors on
  held-out inputs by only 1.48\% relative to diagonal
  scoring, compared with 17.79\% for full-row scoring.

\item In W4A4, MacroFit achieves lower WikiText-2 perplexity
  and higher six-task mean accuracy than per-row MBS on all
  three evaluated LLMs. In our end-to-end Qwen3-8B serving
  benchmark with vLLM on AMD Instinct MI355X, output
  throughput falls by only 0.44\% with per-row scaling
  and by 6.03\% with 128-column scaling relative to MXFP4
  RTN. Per-row scaling increases mean time to first token
  (TTFT) by 0.57\% and mean time per output token (TPOT)
  by 0.41\% over the same baseline.
\end{itemize}

\section{Background and Related Work}
\label{sec:related}

\paragraph{MXFP4 and macro scaling.}
MXFP4 represents values using E2M1 and assigns one E8M0 scale to
each 32-element block \citep{rouhani2023microscaling,ocp2023mx}.
NVFP4 uses an E4M3 block scale over 16 values together with a
per-tensor FP32 scale \citep{alvarez2025nvfp4}. We use NVFP4 as
an accuracy reference in the MI350X/MI355X setting that motivates
this work. By default, we use even-rounded E8M0 inner block
scales, following the vLLM/Quark MXFP4 implementation
\citep{vllmmxfp4utils}.
Appendix~\ref{app:even} compares this rule with floor rounding
and overflow-aware scaling (OAS) \citep{chhugani2026mxfp4}.
Appendix~\ref{app:gptqcombo} evaluates explicit scale-code search.
For RTN on Qwen3-8B with 32-element groups, even rounding
and OAS yield similar PPL. Floor rounding gives higher PPL
and lower six-task mean accuracy than either rule.

MBS introduces a higher-precision macro factor shared across
multiple MXFP4 blocks \citep{chhugani2026mxfp4}. For the main
W4A4 comparison, we use the MBS factor-selection criterion
with the same group-32 MXFP4 quantizer and per-row scaling
layout as MacroFit. Both methods use the same 16 candidates
$\mathcal{C}=\{1+j/16\}_{j=0}^{15}$. MBS minimizes squared
weight reconstruction error. MacroFit minimizes squared
weight-induced layer-output error under fixed quantized
activations. We also evaluate 128-column macro-factor sharing
as in \citet{chhugani2026mxfp4}.

\paragraph{Activation-aware quantization and second-order methods.}
Activation-aware quantization methods use input statistics to
account for how weight errors affect model outputs. GPTQ
quantizes weights column by column, compensating for rounding
errors via inverse-Hessian updates to the remaining weights
\citep{frantar2023gptq}. AWQ uses activation magnitudes to
identify salient channels and applies equivalent scaling
transformations \citep{lin2024awq}. OmniQuant learns clipping
bounds and equivalent transformations by reconstructing
transformer-block outputs \citep{shao2024omniquant}.

With a separate E8M0 scale per block, the number of joint
assignments grows exponentially with the block count. SoScale
scores candidate scales using each block's Hessian submatrix,
then uses the inverse Hessian to propagate the quantization
error to subsequent weights
\citep{zhao2026soscale}. MacroFit retains standard MXFP4 group
quantization and scores all groups jointly for each of 16
candidate row factors. This search is independent of error
compensation and can precede GPTQ or SoScale-style
quantization (Appendix~\ref{app:gptqcombo}).

\section{Method}
\label{sec:method}

\subsection{Problem Formulation and Motivation}
\label{sec:setup}

Consider a linear layer $Y=XW^\top$, where
$X\in\mathbb{R}^{T\times d}$ is the input activation matrix and
$W\in\mathbb{R}^{m\times d}$ is the weight matrix. Let $Q_w$
denote the MXFP4 weight quantizer and $Q_a$ the deployed
activation quantizer. By default, $Q_a$ uses MBS-Static to compute
one macro factor per token from its maximum absolute activation value
(Appendix~\ref{app:actplain}). We write their outputs as
dequantized values, so $\hat X=Q_a(X)$ is the
activation matrix used in the quantized dot product.

In the per-row layout, each output row
$w_r\in\mathbb{R}^{1\times d}$ has its own macro factor $c_r$
drawn from the common candidate set
$\mathcal C=\{1+j/16\}_{j=0}^{15}$. The same candidate determines
the rounding errors of every MXFP4 group in the row. Under candidate
$c$, the reconstructed row and its weight error are
\[
\hat w_r(c)=Q_w(cw_r)/c,\qquad
\Delta w_r(c)=\hat w_r(c)-w_r.
\]
Away from exponent limits, doubling the input doubles the block
scale, so $\hat w_r(2c)=\hat w_r(c)$. MacroFit uses the 16-point MBS grid to
sample one such interval, $[1,2)$.
For a vector $\mathbf c=(c_1,\ldots,c_m)\in\mathcal C^m$,
row $r$ of $\hat W(\mathbf c)$ is $\hat w_r(c_r)$. The three
layer-local squared errors are
\[
\begin{aligned}
E_W(\mathbf c)
&=\|\hat W(\mathbf c)-W\|_F^2,\\
E_{\mathrm{weight}}(\mathbf c)
&=\|\hat X(\hat W(\mathbf c)-W)^\top\|_F^2,\\
E_{\mathrm{W4A4}}(\mathbf c)
&=\|\hat X\hat W(\mathbf c)^\top-XW^\top\|_F^2.
\end{aligned}
\]
Macro Block Scaling (MBS) minimizes the weight reconstruction
error $E_W$. MacroFit targets $E_{\mathrm{weight}}$, the output
perturbation introduced by weight quantization under fixed
quantized activations. $E_{\mathrm{W4A4}}$ measures the complete
W4A4 layer-output error, including activation quantization
error and its interaction with weight error.

Unless otherwise specified, calibration uses 128 Pile texts
truncated to at most 512 tokens each. In the default per-row
setting, a reference forward pass with W4A4 MBS supplies the
input $X$ to each projection. We apply $Q_a$ to this input once for all
candidate scores at that projection. Thus, $X$ includes the
effects of upstream quantization, and all weight candidates are
compared using the same $\hat X$.

MBS selects each factor by minimizing
$\mathcal L_{\mathrm{w}}^{(r)}(c)=\|\Delta w_r(c)\|_2^2$,
giving all channels equal weight. The corresponding squared
output perturbation is
\[
\begin{aligned}
\mathcal L_H^{(r)}(c)
&=\|\Delta w_r(c)\hat X^\top\|_2^2\\
&=\Delta w_r(c)H\Delta w_r(c)^\top,\qquad
H=\hat X^\top\hat X.
\end{aligned}
\]
We call $H$ the empirical activation Hessian. It is the Hessian
of $\tfrac12\|\hat X e\|_2^2$ with respect to the weight-error
vector $e=\Delta w_r(c)^\top$. Equivalently, $H$ is the
unnormalized Gram matrix of the quantized calibration
activations. Its diagonal entries measure channel energies, and
$H_{ij}=\sum_t\hat x_{t,i}\hat x_{t,j}$ is the uncentered inner
product of activation columns $i$ and $j$. A candidate with
smaller weight reconstruction error can produce larger output
error if its weight error aligns with a high-energy direction of
$H$. When $H=I$, the two row objectives coincide.

\subsection{Row-Wise Macro-Factor Selection}
\label{sec:macrofit_objective}

\begin{figure*}[t]
\centering
\includegraphics[width=0.98\textwidth]{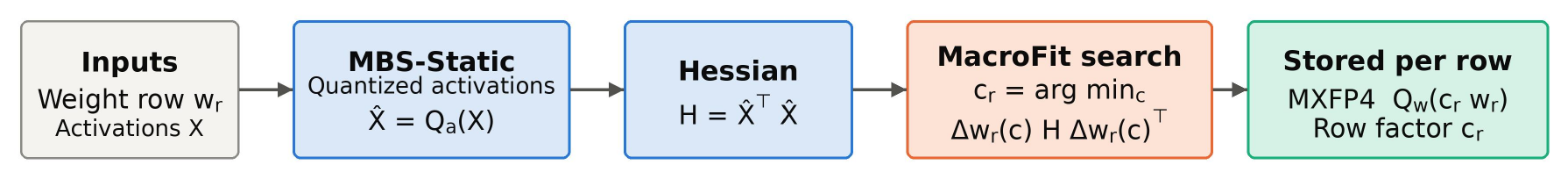}
\caption{MacroFit calibration workflow. The activation quantizer
supplies $\hat X=Q_a(X)$ for the empirical Hessian
$H=\hat X^\top\hat X$. For each weight row $w_r$, MacroFit selects
the factor $c_r$ minimizing
$\Delta w_r(c)H\Delta w_r(c)^\top$ on the candidate grid.
It stores $Q_w(c_r w_r)$ and $c_r$ for inference.}
\label{fig:macrofit_flow}
\end{figure*}

Figure~\ref{fig:macrofit_flow} summarizes the offline search. MacroFit
constructs $H$ from quantized calibration activations and
evaluates the 16 candidate reconstructions of each row. Its
selection rule is
\begin{equation}
c_r^{\mathrm{MacroFit}}\in
\arg\min_{c\in\mathcal C}\mathcal L_H^{(r)}(c).
\label{eq:macrofit_obj}
\end{equation}
For rows with calibration data, we select the smallest
factor among tied minimizers. At fixed
$\hat X$, the squared Frobenius norm sums the squared errors of
the individual output rows,
\[
E_{\mathrm{weight}}(\mathbf c)
=\sum_{r=1}^m\mathcal L_H^{(r)}(c_r).
\]
Each summand depends only on $c_r$. The per-row choices
therefore attain the minimum of the layer's weight-induced
calibration error over $\mathcal C^m$.

Within a row, the same candidate determines the weight errors
of all MXFP4 groups. Partition the $d$ channels into consecutive
blocks of width $B$. For a fixed $r$ and $c$, let $e_k$ be the
column vector of weight errors in block $k$ and $H_{k\ell}$
the corresponding block of $H$. The dense score decomposes as
\begin{equation}
\begin{aligned}
\mathcal L_H^{(r)}(c)
&=\underbrace{\sum_k e_k^\top H_{kk}e_k}_{\text{within blocks}}\\
&\quad+\underbrace{2\sum_{k<\ell}e_k^\top H_{k\ell}e_\ell}
_{\text{across blocks}}.
\end{aligned}
\label{eq:block_decomp}
\end{equation}
Block-diagonal scoring retains the first sum. At $B=32$,
each block aligns with one MXFP4 group. For a fixed row factor,
MXFP4 quantizes each group separately, while the GEMM reduction
sums their partial dot products. For each token, Block-32 sums
the squared errors of these partial dot products. Dense squares
the sum of their errors. The second sum in Eq.~\eqref{eq:block_decomp}
captures how these errors reinforce or cancel one another.
A candidate can overcome a higher
within-group loss if its cross-group contribution is lower by
more than that gap (Section~\ref{sec:cross_group}). A wider
aligned block, such as $B=128$, also retains interactions
between MXFP4 groups in that block. With $B=1$, Diagonal
scoring retains only channel energies $H_{ii}$. With $B=d$,
a single block recovers the Dense objective. All rules select
one row factor from the same 16 candidates. Proposition~\ref{prop:block_limit}
in Appendix~\ref{app:block_limit} shows why the diagonal blocks
alone need not determine the minimizer of the dense objective.

\subsection{Why MacroFit Targets Weight-Induced Output Error}
\label{sec:actcross_term}

For a fixed row $r$, write $e(c)=\Delta w_r(c)^\top$ and
$u_c=\hat X e(c)$. The vector $u_c$ is the output perturbation
due to weight quantization. Let
$v=(\hat X-X)w_r^\top$ denote the output perturbation due to
activation quantization with the original weights. MacroFit uses
$\hat Xw_r^\top$ as the reference output. The complete W4A4
objective (Full) uses $Xw_r^\top$ at the same projection input.
Thus,
\begin{equation}
\begin{aligned}
E_{\mathrm{weight}}^{(r)}(c)
&=\|u_c\|_2^2=e(c)^\top H e(c),\\
E_{\mathrm{W4A4}}^{(r)}(c)
&=\|u_c+v\|_2^2\\
&=\|u_c\|_2^2+2\langle u_c,v\rangle+\|v\|_2^2.
\end{aligned}
\label{eq:actcross}
\end{equation}
Both Dense MacroFit and Full include the cross-group weight-error
terms in $\|u_c\|_2^2$ given by Eq.~\eqref{eq:block_decomp}
at $B=32$. Full also scores the interaction
$2\langle u_c,v\rangle$ between weight and activation errors.
The activation-only term $\|v\|_2^2$ is constant over weight
candidates on the common inputs.

Let $h$ be the factor selected by Dense MacroFit. Another
candidate $f$ has strictly lower complete W4A4 loss than $h$
exactly when
\[
2\langle u_h-u_f,v\rangle
>
\|u_f\|_2^2-\|u_h\|_2^2.
\]
The left side is the reduction in the signed
weight--activation interaction. Full can favor a larger
weight-induced perturbation if it cancels enough of the
activation residual. Using $\hat Xw_r^\top$ as the reference
lets MacroFit isolate the effect of quantizing the weights.
Section~\ref{sec:calibration_objectives} compares both criteria on
held-out activations and in end-to-end evaluation.

\subsection{Candidate Search and Computational Cost}
\label{sec:search_cost}

The search evaluates $C=|\mathcal C|=16$ candidates per output
row. This count is independent of the number of MXFP4 groups
in the row. For each candidate, we quantize and score the full
row of $d$ input channels. The quadratic score is well-defined
even for a singular $H=\hat X^\top\hat X$ and can be evaluated
directly without inversion.

For routed MoE projections, each expert constructs its
activation statistics from the calibration tokens assigned to
it. In Qwen3.5-35B-A3B we replay the BF16 router's assignments
during calibration (Appendix~\ref{app:protocol}). The 10,240 routed
experts (40 layers with 256 experts each) receive a median of
1,242 tokens, below the gate and up
projections' input width of 2,048. At least half of their Gram
matrices are therefore singular in exact arithmetic. An expert
that receives no calibration tokens uses MBS to select its
factors.

The Hessian block width $B$ determines which channel inner products
enter the offline score. The weight-factor sharing width $G$
determines how many input columns share a deployed factor.
For example, $B=128$ with $G=d$ scores blocks of 128
channels and selects one factor for the entire row. With
$G=128$, one deployed factor covers four consecutive
32-element MXFP4 groups.

For a layer with $m$ output rows and a factor per row,
scoring all candidates after the activation statistics are
available costs $O(Cmd^2)$ operations with Dense,
$O(CmdB)$ with $B$-channel block-diagonal scoring, and
$O(Cmd)$ with Diagonal. Storing the retained FP32 Hessian
entries takes $O(d^2)$, $O(dB)$, and $O(d)$ space per
projection, respectively. Accumulating just those entries
over $T$ calibration tokens takes $O(Td^2)$, $O(TdB)$,
and $O(Td)$ operations. The Hessian is discarded after
offline selection. At inference the kernel uses the stored
MXFP4 weights and row factors, retains the standard MXFP4
multiply-accumulate loop, and applies the macro-factor
rescaling in the epilogue.

\section{Experiments}
\label{sec:exp}

\subsection{Experimental Setup and Metrics}
\label{sec:expsetup}

In the main W4A4 evaluation, we quantize the text-decoder
linear layers to MXFP4 with 32-element groups and keep the
embeddings and LM head in BF16. By default, MacroFit uses one
weight macro factor per output row and one MBS-Static activation
factor per token. It selects weight factors using a dense
empirical activation Hessian estimated from 128 Pile texts of
up to 512 tokens each. We evaluate model quality with
simulated MXFP4 quantization. Appendix~\ref{app:protocol}
gives the model-specific MMLU-Pro sampling, GSM8K prompting,
and MoE routing protocols.

We report WikiText-2 word perplexity (PPL) and six task scores.
MMLU-Pro and GSM8K use exact match on extracted answers.
HellaSwag, ARC-Challenge, and ARC-Easy use length-normalized
accuracy (\texttt{acc\_norm}), and WinoGrande uses accuracy.
Average (Avg.) is the unweighted arithmetic mean of the six
percentage scores. Bold PPL and Average values mark the lowest
PPL and highest mean among quantized methods in each
comparison.

For each layer, we compute quantization signal-to-noise ratio
(QSNR) as
\[
\mathrm{QSNR}=10\log_{10}(S/E)\ \mathrm{dB}.
\]
For weight reconstruction, $S=\|W\|_F^2$ and $E=E_W$.
For output reconstruction, both metrics use the reference
energy $S=\|XW^\top\|_F^2$, where $X$ is the held-out
projection input before local activation quantization and
$\hat X=Q_a(X)$. The two sums of squared errors (SSE) from
Section~\ref{sec:setup} are
\[
\begin{aligned}
E_{\mathrm{weight}}
&=\|\hat X(\hat W-W)^\top\|_F^2,\\
E_{\mathrm{W4A4}}
&=\|\hat X\hat W^\top-XW^\top\|_F^2.
\end{aligned}
\]
W4A16 uses $X$ in place of $\hat X$ in
$E_{\mathrm{weight}}$ (Appendix~\ref{app:denseanalysis}).
For output QSNR, we accumulate energies over 64 held-out
WikiText-2 windows per layer, then report means, percentiles,
or win rates across layers. When reporting output error as a
percentage of reference energy, we pool the sums over
projections before dividing,
$100\sum_\ell E_\ell/\sum_\ell S_\ell$.

\subsection{Scaling Granularity: Quality--Efficiency Trade-off}
\label{sec:granularity_tradeoff}

We first examine how weight-factor sharing granularity affects
quantization quality and inference cost.
Table~\ref{tab:weightwidth_main} compares MBS and MacroFit at five
matched weight-factor sharing widths while keeping activation
scaling fixed. Tables~\ref{tab:scaling_latency}
and~\ref{tab:scaling_serving} report kernel latency and
end-to-end serving performance on MI355X, respectively.

On Qwen3-8B, finer-grained scaling allows more factors per
weight row, although the relative quality of the tested
configurations is not strictly monotonic.
For MacroFit, 128-column sharing yields 13.19 PPL and 67.97\%
mean accuracy, compared with 13.31 and 67.61\% for per-row
sharing. The 128-column layout requires partial-sum
rescaling within the reduction. In the evaluated MI355X
configuration, the 128-column kernel has 1.45$\times$ the
latency of the MXFP4 baseline, while per-row scaling has
1.03$\times$ the latency.

The end-to-end serving measurements show a similar difference.
With 128 concurrent requests, each using 8K input and 1K
output tokens, per-row scaling reduces output throughput by
0.44\% relative to MXFP4 RTN. Its mean and P99 TTFT increase
by 0.57\% and 0.58\%, respectively, while mean TPOT increases
by 0.41\%. By comparison, 128-column scaling reduces output
throughput by 6.03\%, increases mean and P99 TTFT by 11.45\%
and 11.00\%, and increases mean TPOT by 5.04\%.

We therefore adopt per-row scaling as the default layout.
It requires a single rescaling per dot product and yields
throughput close to MXFP4 RTN in this workload. We next
test whether activation-aware factor selection improves
accuracy at this granularity.

\begin{table}[ht]
\centering\small
\caption{Weight macro-factor sharing on Qwen3-8B with one
activation factor per token. MacroFit scores each weight segment
with the dense Hessian restricted to that segment.}
\label{tab:weightwidth_main}
\setlength{\tabcolsep}{4pt}
\begin{tabular}{@{}lrrrr@{}}
\toprule
& \multicolumn{2}{c}{WikiText-2 PPL}
& \multicolumn{2}{c}{Six-task mean (\%)}\\
\cmidrule(lr){2-3}\cmidrule(lr){4-5}
Sharing & MBS & MacroFit & MBS & MacroFit\\
\midrule
Per row     & 13.82 & 13.31 & 67.12 & 67.61\\
256 columns & 13.67 & 13.36 & 65.45 & 67.14\\
128 columns & 13.60 & 13.19 & 66.46 & 67.97\\
64 columns  & 13.24 & 13.20 & 68.05 & 67.90\\
32 columns  & 13.22 & 13.11 & 66.67 & 68.18\\
\bottomrule
\end{tabular}
\end{table}

\begin{table}[t]
\centering\footnotesize
\caption{End-to-end Qwen3-8B W4A4 decoder serving on MI355X
with vLLM's ROCm Triton backend. The two scaling layouts
share one weight factor per row or per 128 input columns.
All runs use the same scheduler settings and 128 concurrent
requests (8K input and 1K output tokens each). TTFT denotes time
to first token, P99 its 99th percentile, and TPOT time per
output token. Percentages are relative to MXFP4 RTN.}
\label{tab:scaling_serving}
\setlength{\tabcolsep}{2pt}
\begin{tabular}{@{}lrrrr@{}}
\toprule
& \multicolumn{2}{c}{TTFT (ms)} & Mean TPOT & Output\\
\cmidrule(lr){2-3}
Scaling method & Mean & P99 & (ms/token) & (tok/s)\\
\midrule
MXFP4 baseline & 15432 & 31427 & 53.54 & 1853.2\\
\addlinespace[2pt]
Per-row & 15520 & 31610 & 53.76 & 1845.0\\
 & \scriptsize $(+0.57\%)$ & \scriptsize $(+0.58\%)$
 & \scriptsize $(+0.41\%)$ & \scriptsize $(-0.44\%)$\\
\addlinespace[2pt]
128-column & 17199 & 34884 & 56.24 & 1741.4\\
 & \scriptsize $(+11.45\%)$ & \scriptsize $(+11.00\%)$
 & \scriptsize $(+5.04\%)$ & \scriptsize $(-6.03\%)$\\
\bottomrule
\end{tabular}
\end{table}

\subsection{Main W4A4 Comparison}
\label{sec:main}

In Table~\ref{tab:main}, MBS and MacroFit rank the same 16 row
factors by weight SSE and weight-induced output SSE,
respectively. RTN uses no macro factors.

MacroFit lowers PPL and raises six-task mean accuracy over MBS on
all three models. The largest PPL reduction is on
Gemma-4-12B (12.39 to 10.93), and the largest six-task gain
is on Qwen3.5-35B-A3B (74.67\% to 75.51\%). MMLU-Pro
accounts for 0.71 percentage points of this gain (six more
correct answers out of 140). On Qwen3-8B, PPL falls from
13.82 to 13.31 and mean accuracy rises from 67.12\% to
67.61\%.

\begin{table*}[t]
\centering\scriptsize
\caption{Main W4A4 evaluation with group-32 MXFP4. MBS and
MacroFit share one weight factor per output row and one activation
factor per token. MMLU-Pro uses 700 questions for Qwen3-8B
and Gemma-4-12B and 140 for Qwen3.5-35B-A3B
(Appendix~\ref{app:protocol}).}
\label{tab:main}
\setlength{\tabcolsep}{3pt}
\begin{tabular}{llrrrrrrrr}
\toprule
Model & Method & PPL & MMLU-Pro & GSM8K & HellaSwag
& WinoGrande & ARC-C & ARC-E & Average\\
\midrule
\multirow{4}{*}{Qwen3-8B}
& BF16 & 12.22 & 60.29 & 88.02 & 74.90 & 68.19 & 56.48 & 80.98 & 71.48\\
& RTN & 13.86 & 55.00 & 84.31 & 71.22 & 64.33 & 50.26 & 73.36 & 66.41\\
& MBS & 13.82 & 55.00 & 83.09 & 70.83 & 65.19 & 53.16 & 75.46 & 67.12\\
& MacroFit & \textbf{13.31} & 54.86 & 84.53 & 71.24 & 66.69 & 52.65 & 75.67 & \textbf{67.61}\\
\midrule
\multirow{4}{*}{Gemma-4-12B}
& BF16 & 8.58 & 50.71 & 64.14 & 81.24 & 73.64 & 61.95 & 85.94 & 69.60\\
& RTN & 13.18 & 37.43 & 41.32 & 75.34 & 70.48 & 54.86 & 81.27 & 60.12\\
& MBS & 12.39 & 37.00 & 44.12 & 77.32 & 70.09 & 56.83 & 81.86 & 61.20\\
& MacroFit & \textbf{10.93} & 37.29 & 49.73 & 77.52 & 69.22 & 55.97 & 81.02 & \textbf{61.79}\\
\midrule
\multirow{4}{*}{Qwen3.5-35B-A3B}
& BF16 & 7.46 & 76.43 & 90.60 & 82.48 & 74.43 & 61.95 & 79.21 & 77.52\\
& RTN & 8.60 & 68.57 & 88.48 & 80.10 & 73.16 & 58.28 & 78.66 & 74.54\\
& MBS & 8.46 & 71.43 & 86.43 & 80.75 & 70.80 & 58.96 & 79.67 & 74.67\\
& MacroFit & \textbf{8.36} & 75.71 & 87.19 & 80.72 & 70.88 & 58.96 & 79.59 & \textbf{75.51}\\
\bottomrule
\end{tabular}
\end{table*}

\subsection{Why Cross-Group Error Modeling Matters}
\label{sec:cross_group}

\paragraph{Weight-space and output-space quality.}
We evaluate the per-row checkpoints from Table~\ref{tab:main}
on the same BF16 projection inputs. In all 252 Qwen3-8B
linear layers, MacroFit has lower weight QSNR than MBS
but higher held-out W4A4 output QSNR, with a median output
gain of $0.313$~dB (Appendix Figure~\ref{fig:qsnr}(b),
Table~\ref{tab:qsnrdist}).

\paragraph{Can wider Hessian blocks approximate dense scoring?}
With the 16 candidate reconstructions fixed, wider blocks
reduce output error only if the selected factor changes.
Relative to Diagonal, Block-32 and Block-128 reduce pooled
held-out weight-induced SSE by 0.32\% and 0.82\%, respectively
(Table~\ref{tab:heldout_weight}). Even Block-256, which scores
eight groups jointly, reduces it by only 1.48\%. Dense adds
the interactions between these blocks, bringing the reduction
to 17.79\% against the same baseline. Extending scoring from
Block-256 to the full row accounts for about 92\% of this
total SSE reduction. All reductions use
unrounded totals. Relative to Block-256, Dense lowers held-out
weight-induced SSE in all 252 projections, with a median
reduction of 9.45\% per projection.
In the $B=256$ example in Appendix~\ref{app:block_limit}, negating
cross-block inner products changes the factor selected by
Dense while preserving all Block-256 scores.

\begin{figure*}[t]
\centering
\includegraphics[width=\textwidth]{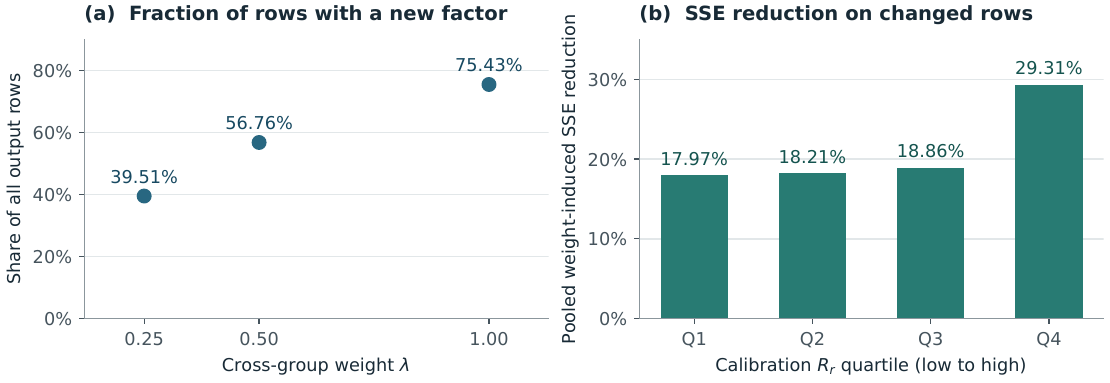}
\caption{Cross-group scoring on Qwen3-8B (default Pile split).
(a) At each $\lambda$, the fraction of rows where at least one
candidate has strictly lower calibration loss than the Block-32 minimizer.
(b) Relative reduction in pooled weight-induced SSE on 64 held-out
WikiText-2 windows. Within each calibration $R_r$ quartile, SSE is
summed over rows where Dense and Block-32 select different factors,
using the Block-32 sum as the reference.}
\label{fig:crossgroup_effects}
\end{figure*}

\paragraph{How cross-group interactions change factor selection.}
Even a large cross-group term leaves the ranking unchanged
if it shifts all scores equally. To isolate this term, we
compare Dense with Block-32, which retains exactly the
within-group terms in
Eq.~\eqref{eq:block_decomp}. Let $\mathcal L_{32}(c)$ be its
loss for candidate $c$ and
$C(c)=\mathcal L_H(c)-\mathcal L_{32}(c)$ the signed
cross-group contribution. We vary its weight in
$\mathcal L_{32}(c)+\lambda C(c)$ from $\lambda=0$
(Block-32) to $\lambda=1$ (Dense). Let $b$ minimize the Block-32
loss. A candidate $c$ has strictly lower loss than $b$ at
$\lambda$ if and only if
\[
\lambda[C(b)-C(c)] >
\mathcal L_{32}(c)-\mathcal L_{32}(b).
\]
On the default Qwen3-8B calibration split, even half the
cross-group contribution ($\lambda=0.50$) suffices to
overturn the Block-32 choice on 56.76\% of output rows.
With the full contribution ($\lambda=1$), this fraction
rises to 75.43\% (Figure~\ref{fig:crossgroup_effects}(a)).
On these rows, the median ratio of the decrease in the
cross-group term to the increase in within-group loss is 3.02.

Across the full candidate rankings, the median within-row
Kendall's $\tau_b$ is 0.350 for Dense versus Block-32 and
0.333 for Dense versus Diagonal (Table~\ref{tab:crossgroup_winners}). Dense and Diagonal select
different factors on 75.62\% of rows. On 93.36\% of those
rows, Block-32 assigns lower loss to the factor selected by
Diagonal than to the one selected by Dense. Adding the
cross-group term reverses their ranking.

\begin{table}[t]
\centering\footnotesize
\caption{Dense versus Diagonal and Block-32 on Qwen3-8B.
We evaluate factor selection on the default calibration
split and weight-induced output SSE on 64 held-out
WikiText-2 windows. Kendall's $\tau_b$ is the median
within-row rank correlation over 16 candidates. Disagreement
is the fraction of all rows selecting different factors. On
changed rows, the win rate is the fraction with lower Dense
SSE, and the pooled reduction is the relative decrease in
their summed SSE against the baseline.}
\label{tab:crossgroup_winners}
\setlength{\tabcolsep}{2.5pt}
\begin{tabular}{@{}lrrrr@{}}
\toprule
 & & & \multicolumn{2}{c}{Changed rows}\\
\cmidrule(lr){4-5}
Baseline & Kendall's $\tau_b$ & \shortstack{Selection\\disagreement}
 & \shortstack{Dense win\\rate $\uparrow$}
 & \shortstack{Pooled SSE\\reduction $\uparrow$}\\
\midrule
Diagonal & 0.333 & 75.62\% & 70.67\% & 22.11\%\\
Block-32 & 0.350 & 75.43\% & 70.53\% & 21.83\%\\
\bottomrule
\end{tabular}
\end{table}

Dense lowers held-out weight-induced SSE on 70.53\% of the
1,056,699 rows where it selects a different factor from
Block-32. Pooled SSE across all changed rows falls by 21.83\%.

To identify rows most sensitive to cross-group interactions,
we compare the variation of the cross-group term with that
of the Diagonal loss across the same 16 candidates,
\[
R_r =
\frac{\operatorname{Var}_{c\in\mathcal C}[C_r(c)]}
     {\operatorname{Var}_{c\in\mathcal C}
     [\mathcal L_{D,r}(c)]}.
\]
Here
$\mathcal L_{D,r}(c)=\sum_i H_{ii}[\Delta w_r(c)]_i^2$
weights squared channel errors by activation energy. The
median $R_r$ is 3.94. From the lowest to the highest
quartile, Dense--Block-32 disagreement rises from 65.94\%
to 83.80\% (Table~\ref{tab:crossgroup_quartiles}).
Among changed rows, Dense reduces pooled held-out SSE
by 29.31\% in the highest $R_r$ quartile, compared with about
18\% in each of the other three (Figure~\ref{fig:crossgroup_effects}(b)).

\begin{table}[!ht]
\centering\footnotesize
\caption{Hessian scoring on Qwen3-8B with one factor per
output row and the default 128-text Pile calibration. On
64 held-out WikiText-2 windows, all methods use the same
per-row MBS reference pass. $E_{\mathrm{weight}}$ is the
summed weight-induced SSE over 252 projections as a
percentage of their total reference-output energy.}
\label{tab:heldout_weight}
\setlength{\tabcolsep}{3pt}
\begin{tabular}{@{}lrrr@{}}
\toprule
Hessian & $E_{\mathrm{weight}}$ (\%) $\downarrow$
& PPL $\downarrow$ & Avg. (\%) $\uparrow$\\
\midrule
Diagonal & 0.2612 & 13.34 & 66.59\\
Block 32 & 0.2604 & 13.32 & 66.97\\
Block 128 & 0.2591 & 13.36 & 66.79\\
Block 256 & 0.2574 & 13.39 & 66.33\\
Dense & \textbf{0.2147} & \textbf{13.31} & \textbf{67.61}\\
\bottomrule
\end{tabular}
\end{table}

Relative to Diagonal, Dense also reduces pooled held-out
weight-induced error by 17.7\% on Gemma-4-12B and 15.4\%
on Qwen3.5-35B-A3B. The MoE comparison uses Dense factors
refitted on the same Pile samples as in the main evaluation
and pools errors over all 16 projection families, including
attention, shared-expert, and routed-expert projections.
We measure routed expert outputs before mixing.

\subsection{Calibration Sensitivity and Reconstruction Objectives}
\label{sec:calibration_objectives}

\paragraph{Weight-induced error versus complete W4A4 error.}
We compare four row-factor objectives on Qwen3-8B and
Gemma-4-12B (Table~\ref{tab:qwen_objectives}). All four use
the same 16 candidate factors per row, group-32 MXFP4 with
even-rounded E8M0 scales, and MBS-Static activation scaling
per token. A common per-row MBS W4A4 forward pass supplies
the input $X$ to each projection on the first 128 Pile texts.
All candidates share the same $\hat X=Q_a(X)$. Dense MacroFit
measures the output error induced by weight quantization
relative to $\hat XW^\top$. Full measures the complete W4A4
output error relative to $XW^\top$. We fix the selected
factors and repeat the local measurements on 64 nonoverlapping
512-token WikiText-2 windows using the same reference
forward pass. End-to-end PPL and accuracy use each checkpoint's
own activations.

On both models, MBS yields the lowest weight-space SSE,
Diagonal reduces both held-out output errors relative to MBS,
and Dense MacroFit yields the lowest weight-induced output error.
On Gemma-4-12B, Diagonal nevertheless raises PPL and lowers
six-task mean accuracy relative to MBS, while Dense improves
both metrics.

Full yields the lowest complete W4A4 output error. The signed
weight--activation term in Eq.~\eqref{eq:actcross} explains
this result. On Qwen3-8B, Full selects a different
factor from Dense on 413,502 rows. In 413,493 of them,
Full selects a factor with higher weight-induced error
and lower complete W4A4 error on the calibration inputs.
On held-out inputs, the pooled
weight-induced error rises by 0.0077 percentage points of
reference energy and the complete error falls by 0.0113
points (Table~\ref{tab:qwen_objectives}). Since the activation-only
term is fixed, the signed interaction falls by 0.0190 points.

Among changed rows where Full lowers complete calibration
SSE relative to Dense, it retains this advantage on
held-out inputs in 57.79\% of Qwen3-8B rows and 54.06\%
of Gemma-4-12B rows. End-to-end PPL favors Dense on
Qwen3-8B (13.31 vs.\ 13.44) and Full on Gemma-4-12B
(10.88 vs.\ 10.93). The Dense-minus-Full six-task mean
differences are $+0.26$ and $+0.36$ percentage points,
respectively.

\paragraph{Dense and Diagonal scoring across calibrations.}
Across four disjoint Qwen3-8B calibration splits, Dense
improves held-out complete W4A4 output QSNR over Diagonal
in all 252 layers on every split.
The six-task mean difference ranges from $-0.12$ to
$+1.02$ percentage points. Mean accuracy improves at Pile
offsets 0 and 128, and PPL improves at offsets 0 and 512
(Table~\ref{tab:corrsplits}).
Against the fixed per-row MBS baseline, MacroFit lowers PPL on all four
Qwen3-8B splits and raises six-task mean accuracy on two.

On the single Gemma-4-12B split, Dense improves held-out
QSNR in 324 of 328 layers, lowers PPL from 12.94 to 10.93,
and raises the six-task mean by 1.95 percentage points.

\subsection{Offline Calibration Cost}
\label{sec:offline_cost}

On Qwen3-8B, the combined time for accumulation and candidate
search is 284.9\,s with Dense and 261.6\,s with Diagonal,
a difference of 23.3\,s (Table~\ref{tab:offlinecost}).
The 252 dense FP32 Hessians occupy 33.8\,GiB in total.
The largest occupies 0.562\,GiB. We discard all Hessians
after calibration.

\subsection{Inference Implementation and Serving Performance}
\label{sec:deployment}

Let $c_r^w$ be the weight factor selected offline for row
$w_r$ and $c_t^a$ the activation factor for input vector
$x_t$. With $Q_{\mathrm{MXFP4}}$ denoting the dequantized
MXFP4 values (one E8M0 scale per 32 elements), their
quantized dot product is
\[
\hat y_{tr}=
\frac{\left\langle
Q_{\mathrm{MXFP4}}(c_t^a x_t),
Q_{\mathrm{MXFP4}}(c_r^w w_r)
\right\rangle}{c_t^a c_r^w}.
\]
Both factors are constant across the input channels. The
kernel uses the standard MXFP4 multiply-accumulate loop and
applies the reciprocal of their product once in the GEMM
epilogue. With finer macro-factor sharing, the kernel must
rescale each segment's partial dot product before summing
the segments.

Table~\ref{tab:scaling_serving} reports serving latency and output
throughput for both layouts on MI355X.

\section{Conclusion}
\label{sec:conclusion}

We presented MacroFit, a hardware-efficient macro-scaling
method for MXFP4 quantization. Sharing one factor per row
allows the GEMM kernel to rescale each dot product once
after accumulation. For each of the 16 factors on the MBS
grid, MacroFit uses a dense activation Hessian to evaluate
the joint effect of weight errors across all groups in the row.

Across Qwen3-8B, Gemma-4-12B, and Qwen3.5-35B-A3B, MacroFit lowers
WikiText-2 perplexity and raises six-task mean accuracy over
matched per-row MBS in the main W4A4 comparison. On the default
Qwen3-8B split, adding cross-group terms to Block-32 scoring
changes the selected factor on 75.43\% of output rows and
lowers their pooled held-out weight-induced SSE by 21.83\%
(Table~\ref{tab:crossgroup_winners}). In the evaluated
Qwen3-8B vLLM workload on MI355X, per-row scaling reduces
output throughput by only 0.44\% relative to MXFP4 RTN,
compared with a 6.03\% reduction for 128-column scaling.

MacroFit specifically minimizes weight-induced output error under
fixed quantized activations, rather than the complete W4A4
output error or downstream task loss. Full achieves lower
held-out complete W4A4 output error than MacroFit on
Qwen3-8B and Gemma-4-12B. Perplexity
favors MacroFit on Qwen3-8B and Full on Gemma-4-12B
(Table~\ref{tab:qwen_objectives}). We examined variation
across calibration splits only on Qwen3-8B, using four
disjoint sets of Pile texts. Broader evaluation across
calibration corpora and architectures remains an important
direction.

\section*{Reproducibility Statement}

For the main Qwen3-8B result, we use the first 128 Pile
texts with the calibration settings described in
Section~\ref{sec:expsetup}. We use MXFP4 fake quantization
to reproduce perplexity and task-accuracy comparisons
without requiring the deployed GEMM kernel. Evaluation
protocols and model-specific settings are documented in
Appendix~\ref{app:protocol}.

\section*{Impact Statement}

This work aims to improve the accuracy of low-precision
LLM inference on existing accelerators. It does not
introduce new model capabilities. Its potential broader
impact concerns the computational efficiency and energy
consumption of LLM deployment.

\section*{AI Disclosure Statement}

Generative AI tools assisted with exploring research ideas,
designing experiments, implementing and evaluating MacroFit,
analyzing experimental results, preparing figures, and
editing and translating the manuscript. The authors reviewed
and verified the AI-assisted work and take full responsibility
for the reported results and conclusions.

\bibliography{refs}

\begin{thebibliography}{10}
\providecommand{\natexlab}[1]{#1}
\providecommand{\url}[1]{\texttt{#1}}
\expandafter\ifx\csname urlstyle\endcsname\relax
  \providecommand{\doi}[1]{doi: #1}\else
  \providecommand{\doi}{doi: \begingroup \urlstyle{rm}\Url}\fi

\bibitem[Alvarez et~al.(2025)Alvarez, Almog, Chung, Layton, Stosic, Krashinsky, and Aubrey]{alvarez2025nvfp4}
Alvarez, E., Almog, O., Chung, E., Layton, S., Stosic, D., Krashinsky, R., and Aubrey, K.
\newblock {Introducing NVFP4 for Efficient and Accurate Low-Precision Inference}.
\newblock NVIDIA Technical Blog, June 2025.
\newblock URL \url{https://developer.nvidia.com/blog/introducing-nvfp4-for-efficient-and-accurate-low-precision-inference/}.
\newblock Published June 24, 2025.

\bibitem[{AMD}(2026)]{amdquarkeven}
{AMD}.
\newblock {AMD Quark: E8M0 Scale Rounding for MX Formats}.
\newblock Release 0.13, 2026.
\newblock URL \url{https://github.com/amd/Quark/blob/release/0.13/quark/torch/quantization/utils.py#L272-L306}.

\bibitem[Chhugani et~al.(2026)Chhugani, Jeong, Su, Pan, Yang, Ankit, Yu, Deng, Chen, Satish, and Kim]{chhugani2026mxfp4}
Chhugani, J., Jeong, G., Su, B.-Y., Pan, Y., Yang, H., Ankit, A., Yu, J., Deng, S., Chen, Y., Satish, N., and Kim, C.
\newblock {Unveiling the Potential of Quantization with MXFP4: Strategies for Quantization Error Reduction}, 2026.
\newblock URL \url{https://arxiv.org/abs/2603.08713}.
\newblock arXiv:2603.08713.

\bibitem[Frantar et~al.(2023)Frantar, Ashkboos, Hoefler, and Alistarh]{frantar2023gptq}
Frantar, E., Ashkboos, S., Hoefler, T., and Alistarh, D.
\newblock {GPTQ: Accurate Post-Training Quantization for Generative Pre-trained Transformers}.
\newblock In \emph{International Conference on Learning Representations (ICLR)}, 2023.
\newblock URL \url{https://arxiv.org/abs/2210.17323}.
\newblock arXiv:2210.17323.

\bibitem[Lin et~al.(2024)Lin, Tang, Tang, Yang, Chen, Wang, Xiao, Dang, Gan, and Han]{lin2024awq}
Lin, J., Tang, J., Tang, H., Yang, S., Chen, W.-M., Wang, W.-C., Xiao, G., Dang, X., Gan, C., and Han, S.
\newblock {AWQ: Activation-aware Weight Quantization for LLM Compression and Acceleration}.
\newblock In \emph{Proceedings of Machine Learning and Systems (MLSys)}, 2024.
\newblock URL \url{https://arxiv.org/abs/2306.00978}.
\newblock arXiv:2306.00978.

\bibitem[{Open Compute Project}(2023)]{ocp2023mx}
{Open Compute Project}.
\newblock {OCP Microscaling Formats (MX) Specification Version 1.0}.
\newblock Technical report, Open Compute Project Foundation, September 2023.
\newblock URL \url{https://www.opencompute.org/documents/ocp-microscaling-formats-mx-v1-0-spec-final-pdf/}.

\bibitem[Rouhani et~al.(2023)Rouhani, Zhao, More, Hall, Khodamoradi, Deng, Choudhary, Cornea, Dellinger, Denolf, {Stosic Dusan}, Elango, Golub, Heinecke, James-Roxby, Jani, Kolhe, Langhammer, Li, Melnick, Mesmakhosroshahi, Rodriguez, Schulte, Shafipour, Shao, Siu, Dubey, Micikevicius, Naumov, Verrilli, Wittig, Burger, and Chung]{rouhani2023microscaling}
Rouhani, B.~D., Zhao, R., More, A., Hall, M., Khodamoradi, A., Deng, S., Choudhary, D., Cornea, M., Dellinger, E., Denolf, K., {Stosic Dusan}, Elango, V., Golub, M., Heinecke, A., James-Roxby, P., Jani, D., Kolhe, G., Langhammer, M., Li, A., Melnick, L., Mesmakhosroshahi, M., Rodriguez, A., Schulte, M., Shafipour, R., Shao, L., Siu, M., Dubey, P., Micikevicius, P., Naumov, M., Verrilli, C., Wittig, R., Burger, D., and Chung, E.
\newblock {Microscaling Data Formats for Deep Learning}, 2023.
\newblock URL \url{https://arxiv.org/abs/2310.10537}.
\newblock arXiv:2310.10537.

\bibitem[Shao et~al.(2024)Shao, Chen, Zhang, Xu, Zhao, Li, Zhang, Gao, Qiao, and Luo]{shao2024omniquant}
Shao, W., Chen, M., Zhang, Z., Xu, P., Zhao, L., Li, Z., Zhang, K., Gao, P., Qiao, Y., and Luo, P.
\newblock {OmniQuant: Omnidirectionally Calibrated Quantization for Large Language Models}.
\newblock In \emph{International Conference on Learning Representations (ICLR)}, 2024.
\newblock URL \url{https://arxiv.org/abs/2308.13137}.
\newblock arXiv:2308.13137.

\bibitem[{vLLM Project}(2025)]{vllmmxfp4utils}
{vLLM Project}.
\newblock {MXFP4 Quantization Utilities}.
\newblock {vLLM} v0.9.1, 2025.
\newblock URL \url{https://github.com/vllm-project/vllm/blob/v0.9.1/vllm/model_executor/layers/quantization/utils/mxfp4_utils.py}.

\bibitem[Zhao et~al.(2026)Zhao, Li, Zhen, Lin, Yu, and Dong]{zhao2026soscale}
Zhao, P., Li, X., Zhen, H.-L., Lin, W., Yu, X., and Dong, Z.
\newblock {SoScale: Second-Order Scale Search for FP4 Quantization}, 2026.
\newblock URL \url{https://arxiv.org/abs/2611.16426}.
\newblock arXiv:2611.16426.

\end{thebibliography}
\bibliographystyle{icml2027}

\newpage
\appendix
\onecolumn

\section{Empirical Analysis of Dense Hessian Scoring}
\label{app:denseanalysis}

We examine how cross-group error modeling affects
layer-level reconstruction quality, candidate rankings, and
downstream model performance. Unless otherwise stated, the
Qwen3-8B results use 32-element MXFP4 groups, one weight macro factor
per output row, 128 Pile calibration samples, and 64 held-out
WikiText-2 windows. The evaluation covers 252 linear layers.
Since Qwen3-8B is a dense model, the projection families
comprise attention and MLP projections, with no routed-expert
group.

\subsection{Layer-Level Output Quality Distribution}

We use the frozen MBS and Dense MacroFit row factors from
Table~\ref{tab:main}. To isolate each projection, we take
its inputs from a common BF16 forward pass and quantize
activations only at that projection for W4A4. W4A16 uses
the same weights with the original BF16 inputs.

\begin{figure}[htbp]
\centering
\includegraphics[width=\textwidth]{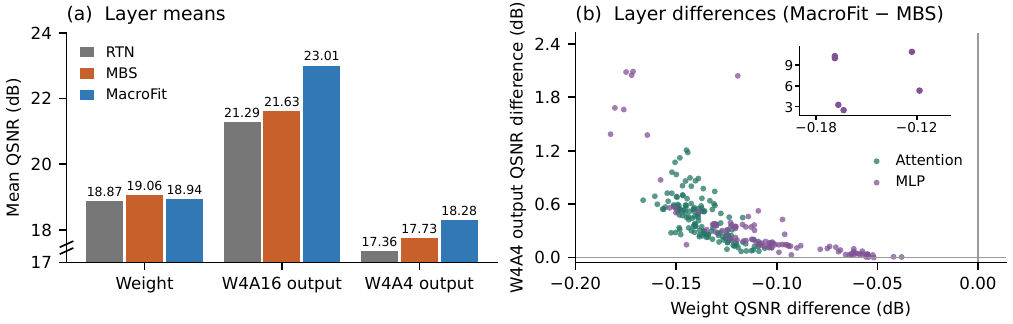}
\caption{Weight and output QSNR on Qwen3-8B. (a) Mean QSNR
over 252 linear layers for group-32 RTN, MBS, and Dense
MacroFit. The vertical axis starts at 17~dB. MBS and MacroFit
share one weight factor per row.
(b) Each point shows the MacroFit-minus-MBS differences in
weight QSNR and held-out complete W4A4 output QSNR for one
layer. The inset shows the six layers with output gains
above $2.4$~dB (maximum $10.88$~dB).}
\label{fig:qsnr}
\end{figure}

\begin{table}[h]
\centering\scriptsize
\caption{Layer-wise QSNR differences. Here $\Delta=$ Dense MacroFit $-$ MBS on
Qwen3-8B. We report the mean, median, and 10th and 90th
percentiles of $\Delta$ in dB. Win rate is the fraction of
layers with positive $\Delta$.}
\label{tab:qsnrdist}
\setlength{\tabcolsep}{4pt}
\begin{tabular}{llrrrrrr}
\toprule
Subset & QSNR Target & Layers & Mean & Median & $P_{10}$ & $P_{90}$ & Win\\
\midrule
All & Weight & 252 & -0.124 & -0.130 & -0.151 & -0.071 & 0.0\%\\
All & Output (W4A16) & 252 & +1.379 & +0.846 & +0.160 & +2.279 & 100.0\%\\
All & Output (W4A4) & 252 & +0.550 & +0.313 & +0.072 & +0.806 & 100.0\%\\
\midrule
q\_proj & Output (W4A4) & 36 & +0.645 & +0.572 & +0.492 & +0.892 & 100.0\%\\
k\_proj & Output (W4A4) & 36 & +0.625 & +0.582 & +0.467 & +0.788 & 100.0\%\\
v\_proj & Output (W4A4) & 36 & +0.285 & +0.271 & +0.213 & +0.377 & 100.0\%\\
o\_proj & Output (W4A4) & 36 & +0.201 & +0.174 & +0.081 & +0.335 & 100.0\%\\
gate\_proj & Output (W4A4) & 36 & +1.145 & +0.364 & +0.223 & +2.285 & 100.0\%\\
up\_proj & Output (W4A4) & 36 & +0.379 & +0.159 & +0.117 & +1.124 & 100.0\%\\
down\_proj & Output (W4A4) & 36 & +0.568 & +0.043 & +0.009 & +0.327 & 100.0\%\\
\bottomrule
\end{tabular}
\end{table}

\begin{figure}[h]
\centering
\includegraphics[width=0.65\linewidth]{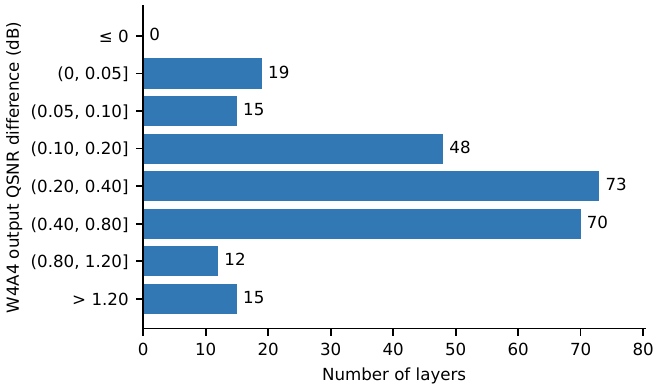}
\caption{Distribution of the held-out W4A4 output QSNR
difference (Dense MacroFit minus MBS) across 252 Qwen3-8B linear layers.
Each bar counts the layers in the indicated interval.}
\label{fig:qsnrdist}
\end{figure}

Across all 252 layers, MacroFit yields lower weight QSNR
and higher W4A16 and W4A4 output QSNR than MBS (Table~\ref{tab:qsnrdist}). The W4A4 gains vary
substantially across projections. For example, the median
gain is $0.043$~dB for MLP down projections and $0.572$~dB
for attention query projections. Across all layers, the mean
gain ($0.550$~dB) exceeds the median ($0.313$~dB), reflecting
a small number of large gains (Figure~\ref{fig:qsnrdist}).

\subsection{Cross-Group Score Variation and Factor Selection}
\label{app:crossgroup_selection}

For the 1,400,832 rows in the 252 Qwen3-8B projections, we score all
16 candidates in FP64 using the same Gram matrix per projection,
accumulated in FP32. Held-out SSE for Dense and Block-32 uses identical quantized
activations from a per-row MBS reference pass. On the default split,
we divide the range of $C(c)$ over the 16 candidates by the row's mean
Block-32 score. The median across rows is 43.29\%. The variance ratio
\[
R_r=\frac{\operatorname{Var}_{c\in\mathcal C}[C(c)]}
         {\operatorname{Var}_{c\in\mathcal C}[\mathcal L_D(c)]}
\]
has an interquartile range of 1.79--9.13, and 87.98\% of rows have
$R_r>1$.

Let $b$ minimize the Block-32 loss for a given row. At least one candidate
has strictly lower loss than $b$ if and only if $\lambda>\lambda_*$,
where
\[
\lambda_*=
\min_{c:\, C(b)>C(c)}
\frac{\mathcal L_{32}(c)-\mathcal L_{32}(b)}{C(b)-C(c)}.
\]
We set $\lambda_*=\infty$ for an empty set and resolve ties by
grid order. On all 1,056,699 changed rows in the default split,
the factor selected by Dense has strictly lower loss than $b$ at
$\lambda=1$. The median $\lambda_*$ across these rows is 0.231.
A candidate minimizing the ratio above may differ from the
factor selected at $\lambda=1$.

\begin{table}[ht]
\centering\small
\caption{Cross-group score variation, factor selection, and held-out
weight-induced output SSE on 64 WikiText-2 windows for the default Qwen3-8B calibration split. Each $R_r$
quartile contains 350,208 rows. Changed is the fraction choosing
different factors under Dense and Block-32. Among changed rows, the
win rate is the fraction with lower Dense SSE, and the pooled reduction
is the fraction of their summed Block-32 SSE saved by Dense.}
\label{tab:crossgroup_quartiles}
\begin{tabular}{lrrr}
\toprule
& & \multicolumn{2}{c}{Held-out SSE on changed rows}\\
\cmidrule(l){3-4}
Calibration $R_r$ quartile & Changed & Dense win rate & Pooled SSE reduction\\
\midrule
Q1 (lowest)  & 65.94\% & 67.37\% & 17.97\%\\
Q2           & 73.88\% & 68.68\% & 18.21\%\\
Q3           & 78.11\% & 70.30\% & 18.86\%\\
Q4 (highest) & 83.80\% & 74.87\% & 29.31\%\\
\bottomrule
\end{tabular}
\end{table}

The relation between $R_r$ and factor changes persists among rows with
a large Diagonal margin. We measure this margin as the gap between the
two lowest Diagonal scores divided by the standard deviation of all 16.
Within the largest-margin quartile, the change rate rises from 58.21\%
in the lowest $R_r$ quartile to 82.23\% in the highest, using quartile
boundaries from all default-split rows. Forming $R_r$ quartiles within
each projection gives a higher change rate in the top than in the bottom
quartile in all 252 projections at Pile offsets 0, 128, and 512, and in
250 of 252 at offset 256. Across these four
splits, Dense lowers held-out weight-induced SSE for 70.53--71.02\% of
changed rows on the same 64 WikiText-2 windows.

\subsection{Held-Out Reconstruction and Calibration Splits}

For the row-level analysis below and the QSNR measurements
in Table~\ref{tab:corrsplits}, we take projection inputs from
a BF16 forward pass and quantize them locally to MXFP4 with
one MBS-Static factor per token.

Using the row factors stored in the Qwen3-8B checkpoints, we evaluate
complete W4A4 output SSE on rows where Dense and Diagonal
select different factors. For each row, let $E_D$ and $E_H$
denote the complete W4A4 output SSE under Diagonal and
Dense scoring, respectively, summed over the same 32,768
held-out tokens.

Among the 1,059,277 rows whose selected factors differ,
Dense achieves lower complete W4A4 SSE on 708,723 rows
(66.91\%), while Diagonal performs better on the remaining
350,554 rows. The mean and median of $E_D-E_H$ are 148.46
and 4.39, respectively. Normalizing each difference by
that row's $E_D$ gives a mean reduction of 4.50\% and a
median reduction of 2.88\%. This complete-output comparison
is distinct from the weight-induced SSE comparison in
Table~\ref{tab:crossgroup_winners}, because it also includes
activation-quantization error and its interaction with
weight error.

The remaining 341,555 rows have identical selected factors
and therefore identical outputs under both scoring rules.
Although Dense does not improve every changed row, it
improves the aggregate held-out layer-output QSNR in the
tested calibration splits.

\begin{table}[h]
\centering\small
\caption{Paired calibrations. Each offset specifies the first
of 128 consecutive Pile texts. Changed is the percentage of
output rows with different factors. $\Delta$QSNR is the mean
of the per-layer W4A4 output-QSNR differences in dB.
The six-task mean weights each benchmark equally. D and H
denote Diagonal and Dense.}
\label{tab:corrsplits}
\begin{tabular}{lrrrrrrr}
\toprule
 & & & & \multicolumn{2}{c}{WikiText-2 PPL}
 & \multicolumn{2}{c}{Six-task mean (\%)}\\
\cmidrule(lr){5-6}\cmidrule(lr){7-8}
Model & Offset & Changed (\%) & $\Delta$QSNR
& D & H & D & H\\
\midrule
Qwen3-8B & 0 & 75.62 & +0.207 & 13.34 & 13.31 & 66.59 & 67.61\\
Qwen3-8B & 128 & 75.43 & +0.206 & 13.33 & 13.35 & 66.71 & 67.47\\
Qwen3-8B & 256 & 75.69 & +0.208 & 13.27 & 13.31 & 66.70 & 66.65\\
Qwen3-8B & 512 & 75.89 & +0.208 & 13.34 & 13.32 & 67.15 & 67.03\\
Gemma-4-12B & 0 & 81.29 & +0.278 & 12.94 & 10.93 & 59.84 & 61.79\\
\bottomrule
\end{tabular}
\end{table}

Table~\ref{tab:corrsplits} compares Dense and Diagonal across
four Qwen3-8B calibration splits and one Gemma-4-12B split.
The four Qwen3-8B splits use offsets 0, 128, 256, and 512
to select the first of 128 consecutive Pile texts.
The changed-row percentage measures how often the selected
factor differs. $\Delta$QSNR is the mean of the per-layer
W4A4 output-QSNR differences, and the six-task mean weights
the six benchmarks equally.

The layer-level output-QSNR gain is similar across the four
Qwen3-8B splits (+0.206 to +0.208 dB). In contrast, the
downstream metrics show split-dependent behavior: Dense
improves the six-task mean on two splits and decreases it
on the other two. Perplexity also improves on two of the
four splits. Thus, consistent local output-QSNR gains do
not guarantee consistent downstream metric gains. The
Gemma-4-12B row is a separate single-split result and
should not be interpreted as evidence of cross-calibration
robustness for that model.

\begin{table}[htbp]
\centering\footnotesize
\caption{Per-row factor-selection objectives. The three term
columns refer to Eq.~\eqref{eq:actcross}. Full's
activation-only term is constant across candidates. Changed
is the percentage of rows with a different factor from Dense
MacroFit. $E_W$ is normalized by
$\sum_\ell\|W_\ell\|_F^2$ and both held-out errors by
$\sum_\ell\|X_\ell W_\ell^\top\|_F^2$. All three are
percentages. Bold marks the lowest error or PPL and highest
mean accuracy per model.}
\label{tab:qwen_objectives}
\setlength{\tabcolsep}{2.6pt}
\begin{tabular}{@{}llccc rrrrrr@{}}
\toprule
& & \multicolumn{3}{c}{Terms in the objective}
& & & \multicolumn{2}{c}{Held-out output}
& \multicolumn{2}{c}{End to end}\\
\cmidrule(lr){3-5}\cmidrule(lr){8-9}\cmidrule(l){10-11}
Model & Objective & Weight-induced & $\|v\|^2$ & $2\langle u_c,v\rangle$
& Changed & $E_W\downarrow$
& $E_{\mathrm{weight}}\downarrow$
& $E_{\mathrm{W4A4}}\downarrow$
& PPL $\downarrow$ & Avg. (\%) $\uparrow$\\
\midrule
\multirow{4}{*}{Qwen3-8B}
& Weight SSE (MBS) & None & No & No & 84.73 & \textbf{1.2389} & 0.3564 & 0.8569 & 13.82 & 67.12\\
& Diagonal & Diag. approx. & No & No & 75.62 & 1.2611 & 0.2612 & 0.7603 & 13.34 & 66.59\\
& Dense MacroFit & Exact & No & No & 0.00 & 1.2709 & \textbf{0.2147} & 0.7091 & \textbf{13.31} & \textbf{67.61}\\
& Full & Exact & Yes & Yes & 29.52 & 1.2721 & 0.2224 & \textbf{0.6978} & 13.44 & 67.35\\
\midrule
\multirow{4}{*}{Gemma-4-12B}
& Weight SSE (MBS) & None & No & No & 87.25 & \textbf{1.2486} & 0.5971 & 1.3158 & 12.39 & 61.20\\
& Diagonal & Diag. approx. & No & No & 81.29 & 1.2736 & 0.4850 & 1.1972 & 12.94 & 59.84\\
& Dense MacroFit & Exact & No & No & 0.00 & 1.2888 & \textbf{0.3990} & 1.1053 & 10.93 & \textbf{61.79}\\
& Full & Exact & Yes & Yes & 37.25 & 1.2906 & 0.4323 & \textbf{1.0797} & \textbf{10.88} & 61.43\\
\bottomrule
\end{tabular}
\end{table}

\section{Even-Rounded E8M0 and OAS}
\label{app:even}

MBS and MacroFit use the even-rounded E8M0 rule implemented
by Quark's \texttt{even\_round} utility \citep{amdquarkeven}.
Under the definitions below,
this rule agrees with the overflow-aware scaling (OAS)
rule of \citet{chhugani2026mxfp4}, except at the boundary
$m=7/4$.

Let $a>0$ be the absolute maximum in one MXFP4 group and
write $a=m2^e$, where $m\in[1,2)$. Let $s$ be the E8M0
dequantization scale and $u=a/s$ the normalized block
maximum before E2M1 rounding and clipping. Since the
largest finite E2M1 level is $6=1.5\cdot2^2$, the scale
rule determines the position of $u$ relative to the E2M1
grid. For even-rounded E8M0, the exponent-changing
boundary within one octave is $m=7/4$:
\[
s_{\mathrm{even}}(a)=
\begin{cases}
2^{e-2}, & m<7/4,\\
2^{e-1}, & m\ge 7/4,
\end{cases}
\qquad
\frac{a}{s_{\mathrm{even}}(a)}=
\begin{cases}
4m\in[4,7), & m<7/4,\\
2m\in[3.5,4), & m\ge 7/4.
\end{cases}
\]
OAS first chooses the power-of-two scale that maps the
block maximum to $(3,6]$. If the normalized maximum $u$ is
at most $3.5$, OAS halves the scale. In the same notation,
\[
s_{\mathrm{OAS}}(a)=
\begin{cases}
2^{e-2}, & m\le 7/4,\\
2^{e-1}, & m>7/4,
\end{cases}
\qquad
\frac{a}{s_{\mathrm{OAS}}(a)}=
\begin{cases}
4m\in[4,7], & m\le 7/4,\\
2m\in(3.5,4), & m>7/4.
\end{cases}
\]
Thus, the two rules select the same E8M0 exponent for
every nonzero block except the tie case $m=7/4$. At this
boundary, even rounding maps the maximum to $u=3.5$,
which rounds to the E2M1 level 4, whereas OAS maps it
to $u=7$, which clips to the maximum E2M1 level 6.
The relative error of the block maximum has magnitude
$1/7$ under both rules, but opposite signs. Other elements
in the same block can also differ because the OAS scale
is half the even-rounded scale.

On Qwen3-8B, 0.70\% of 32-element weight blocks fall on
this boundary. Replacing even rounding with OAS changes
pooled weight QSNR from 18.885 to 18.892 dB. With MBS, the same
substitution increases perplexity by 0.03 when both rules
receive identical BF16 inputs.

\begin{table}[h]
\centering\scriptsize
\caption{E8M0 rounding on Qwen3-8B with group-32 W4A4 RTN.
Scores follow the definitions in Section~\ref{sec:expsetup}.}
\label{tab:even}
\setlength{\tabcolsep}{3pt}
\begin{tabular}{lrrrrrrrr}
\toprule
Method & PPL & MMLU-Pro & GSM8K & HellaSwag & WinoGrande & ARC-C & ARC-E & Average\\
\midrule
floor (pre-OAS baseline) & 14.04 & 51.71 & 82.03 & 70.83 & 63.30 & 50.60 & 72.69 & 65.19\\
even & \textbf{13.86} & 55.00 & 84.31 & 71.22 & 64.33 & 50.26 & 73.36 & \textbf{66.41}\\
OAS & 13.91 & 55.14 & 83.32 & 70.87 & 64.80 & 48.98 & 73.02 & 66.02\\
\bottomrule
\end{tabular}
\end{table}

We use even-rounded E8M0 scales for both MacroFit and MBS so
that the main comparison isolates the effect of outer-factor
selection rather than a difference in the inner-scale
rounding rule. For Qwen3-8B RTN (Table~\ref{tab:even}),
even rounding and OAS yield similar perplexity (13.86
and 13.91, respectively). Floor rounding performs worse
on both perplexity and the six-task mean in this comparison.
These results characterize the tested Qwen3-8B setting;
they are not intended to establish a universal ranking of
E8M0 rounding rules.

\section{Limits of Block-Diagonal Scoring for Shared Macro-Factor Selection}
\label{app:block_limit}

\begin{proposition}
\label{prop:block_limit}
For any positive multiple $B$ of 32, there exist a weight row of
width $2B$ and two positive definite activation Gram matrices with
identical $B\times B$ diagonal blocks but different unique Dense
minimizers on the 16-factor grid $\mathcal C$. Any deterministic
rule that selects a factor in $\mathcal C$ using only the row and
these diagonal blocks incurs more than $1.84$ times the minimum
weight-induced calibration loss on at least one of the two inputs.
\end{proposition}

\begin{proof}
Let $I=I_B$ and let $\mathbf 1$ denote the length-$B$ vector of ones.
Choose
\[
  w=\left[\mathbf 1^\top,\ \tfrac{15}{8}\mathbf 1^\top\right],
  \qquad
  H_\pm=\begin{bmatrix}4I&\pm 3I\\ \pm 3I&4I\end{bmatrix}.
\]
Both Gram matrices have eigenvalues 1 and 7. Stacking three copies of $[I,\pm I]$
with $[I,0]$ and $[0,I]$ gives inputs with Gram matrix $H_\pm$.
Static per-token scaling by $3/2$ and group-32 MXFP4 quantization
reconstruct these inputs exactly.

Write $c=k/16$ for $k=16,\ldots,31$. Each MXFP4 group lies entirely
in one half of the row. Let $a_k$ and $b_k$ be the two constant values
in $Q_w(cw)$ before division by $c$. The even-rounded E8M0 rule
(Appendix~\ref{app:even}) and E2M1 rounding give
\[
\begin{array}{c|ccccc}
 k & 16\text{--}19 & 20\text{--}21 & 22\text{--}27 & 28\text{--}29 & 30\text{--}31\\
 \hline
 (a_k,b_k) & (1,2) & (3/2,2) & (3/2,3) & (2,3) & (2,4)
\end{array}
\]
where Triton rounds the E2M1 midpoint 5 to 6 at $k=20$.
The errors and normalized Dense losses are
\[
  x_k=\frac{16a_k}{k}-1,\qquad
  y_k=\frac{16b_k}{k}-\frac{15}{8},\qquad
  \ell_\pm(k)=\frac{\mathcal L_{H_\pm}(k/16)}{4B}
  =x_k^2+y_k^2\pm\tfrac32 x_ky_k.
\]
Substitution gives $x_k^2+y_k^2\ge 1/64$ except at $k=17,25,26$.
Since $\ell_\pm(k)\ge (x_k^2+y_k^2)/4$, all other candidates have
loss at least $1/256$ on both inputs. The three remaining cases give
\[
\begin{array}{c|rr|cc}
 k & x_k & y_k & \ell_+(k) & \ell_-(k)\\
 \hline
 17 & -1/17 & 1/136 & 53/18496 & 77/18496\\
 25 & -1/25 & 9/200 & 37/40000 & 253/40000\\
 26 & -1/13 & -3/104 & 109/10816 & 37/10816
\end{array}
\]
Block-$B$ minimizes $x_k^2+y_k^2$ at $k=17$ for both inputs.
Dense uniquely selects $k=25$ for $H_+$ and $k=26$ for $H_-$.
Both choices yield identical MXFP4 blocks before rescaling, with
$(a_k,b_k)=(3/2,3)$. Changing only $1/c$ reverses the sign of
$y_k$, the reconstruction error in the row's second half.
The errors partially cancel on $[I,I]$ at $k=25$ and on $[I,-I]$ at $k=26$.

A rule observing only $w$ and the diagonal blocks must return the
same $k$ for both inputs. If it chooses $k=25$, its loss ratio on
$H_-$ is $(253/40000)/(37/10816)=42757/23125>1.84$.
For every other choice, its ratio on $H_+$ is at least
$(53/18496)/(37/40000)>3$.
\end{proof}

This bound concerns calibration loss with a fixed partition.
Scoring full dot products also captures cross-block interactions
without storing $H$. Section~\ref{sec:cross_group} reports held-out results.

\section{Activation Quantizer Used to Construct the Hessian}
\label{app:actplain}

MacroFit constructs $H=\hat X^\top\hat X$ using the deployed
activation quantizer. In the main experiments, MBS-Static
computes one factor per token. For a nonzero input $x_t$, let
$m_t$ be the unsigned integer encoded by the top eight FP32
fraction bits of $6/\max(\|x_t\|_\infty,10^{-30})$.
We set $c_t^a=1+m_t/256$ for nonzero inputs and $c_t^a=1$
for all-zero inputs.

We replace MBS-Static with plain group-32 MXFP4 RTN throughout
the calibration forward pass, Hessian construction, and inference.
Both configurations use the same dense per-row weight-factor search.

\begin{table}[h]
\centering\scriptsize
\caption{Activation quantizer ablation on Qwen3-8B. ``RTN activation''
is plain MXFP4; ``MBS activation'' is MXFP4 with the
static per-token macro factor.}
\label{tab:actplain}
\setlength{\tabcolsep}{3pt}
\begin{tabular}{lrrrrrrrr}
\toprule
Method & PPL & MMLU-Pro & GSM8K & HellaSwag & WinoGrande & ARC-C & ARC-E & Average\\
\midrule
MacroFit with RTN activation & 13.73 & 55.00 & 83.17 & 71.29 & 66.14 & 51.71 & 77.31 & 67.44\\
MacroFit with MBS activation & \textbf{13.31} & 54.86 & 84.53 & 71.24 & 66.69 & 52.65 & 75.67 & \textbf{67.61}\\
\bottomrule
\end{tabular}
\end{table}

With RTN activation quantization, MacroFit achieves a PPL of
13.73 and a six-task mean of 67.44\%. With MBS-Static, the
corresponding values are 13.31 and 67.61\% (Table~\ref{tab:actplain}).
This comparison changes both the deployed activation
quantizer and the activation stream used to score weight
factors. It therefore measures their joint effect,
rather than isolating the effect of Hessian construction
alone. The results support the MBS-Static activation path
for the default configuration, but do not establish that
it is optimal for every model or deployment setting.

\section{Macro-Factor Sharing and Group-16 MXFP4}
\label{app:pergroup}

\paragraph{Weight macro-factor sharing and selection objective.}
Table~\ref{tab:weightwidth_main} compares MBS and MacroFit at
five weight-factor sharing widths on Qwen3-8B. All ten
configurations use the same 16 candidate factors,
32-value MXFP4 groups with even-rounded E8M0 scales,
and one static activation factor per token. We collect
one calibration Hessian $H$ per projection on the common
per-row MBS reference stream using 128 Pile samples,
then evaluate each quantized model end to end.

For a segment $s$ of width $G$, MBS minimizes
$\|e_s(c)\|_2^2$, where $e_s(c)$ is the column vector
of weight errors. MacroFit minimizes
$e_s(c)^\top H_{ss}e_s(c)$ per segment. For a full row,
$H_{ss}=H$. When factors are selected independently
for separate segments, the candidate score includes
channel inner products within each segment but excludes
cross-segment terms. Thus, changing the sharing width
also changes which interactions are represented by
the selection objective.

\paragraph{128-column sharing of weight and activation macro factors.}
On Qwen3-8B, we share both weight and activation macro
factors over 128 input columns and use the same 32-value
MXFP4 groups and even rounding for MBS and MacroFit. With
this layout, switching from MBS to MacroFit lowers WikiText-2
PPL from 13.24 to 12.88 and raises the six-task mean
from 67.67\% to 68.07\%. Appendix~\ref{app:even}
compares even rounding with the OAS rule used by
\citet{chhugani2026mxfp4}, who report 6.2\% average
GEMM overhead on B200 with 128-column sharing.

\paragraph{Group-16 reference.}
Table~\ref{tab:g16ref} compares formats on Qwen3-8B. The MXFP4
variant uses one E8M0 scale per 16 values (32 in the main experiments).
MBS and MacroFit retain one macro factor per 128 input columns.

\begin{table}[h]
\centering\scriptsize
\caption{Qwen3-8B accuracy with 16-value groups. All MXFP4 methods in the table use even rounding. Bold marks the lowest PPL
and the highest six-task mean among quantized models.}
\label{tab:g16ref}
\setlength{\tabcolsep}{3pt}
\begin{tabular}{lrrrrrrrr}
\toprule
Method & PPL & MMLU-Pro & GSM8K & HellaSwag & WinoGrande & ARC-C & ARC-E & Average\\
\midrule
BF16 & 12.22 & 60.29 & 88.02 & 74.90 & 68.19 & 56.48 & 80.98 & 71.48\\
MXFP4 RTN & 13.51 & 54.43 & 84.38 & 71.93 & 65.19 & 52.65 & 75.80 & 67.40\\
NVFP4 RTN & \textbf{12.59} & 57.86 & 85.67 & 73.27 & 66.14 & 55.12 & 79.80 & \textbf{69.64}\\
MBS & 13.03 & 54.71 & 85.29 & 71.93 & 65.11 & 52.39 & 76.68 & 67.69\\
MacroFit & 12.81 & 57.43 & 86.35 & 72.77 & 66.30 & 53.58 & 78.75 & 69.20\\
\bottomrule
\end{tabular}
\end{table}

With 16-value groups, MacroFit achieves a six-task mean accuracy of 69.20\%,
1.51 percentage points above MBS and only 0.44 points below NVFP4 RTN.

\section{Compatibility with Other Quantization Algorithms}
\label{app:gptqcombo}

MacroFit selects row factors independently of subsequent
error compensation or group-scale selection. We evaluate
its compatibility with GPTQ and a SoScale-style MXFP4
implementation on Qwen3-8B.

All configurations use group-32 W4A4 MXFP4. Standalone
GPTQ and SoScale use RTN activations, whereas their MacroFit
combinations use the per-token activation factor from
Table~\ref{tab:main}. GPTQ applies dense-Hessian
sequential weight updates while retaining RTN E8M0
scales. Our SoScale-style implementation combines
GPTQ-style error compensation with group-scale code
search. In the combined configurations, MacroFit first
selects the row-level macro factor, after which the
corresponding second-order procedure operates on the
scaled weights.

\begin{table}[h]
\centering\scriptsize
\caption{GPTQ and SoScale with and without MacroFit on Qwen3-8B
W4A4. SoScale denotes our MXFP4 implementation of
group-scale code search.}
\label{tab:gptqcombo}
\setlength{\tabcolsep}{3pt}
\begin{tabular}{lrrrrrrrr}
\toprule
Method & PPL & MMLU-Pro & GSM8K & HellaSwag & WinoGrande & ARC-C & ARC-E & Average\\
\midrule
GPTQ & 13.74 & 54.14 & 81.88 & 71.33 & 66.38 & 52.39 & 76.77 & 67.15\\
MacroFit + GPTQ & \textbf{13.29} & 56.00 & 83.17 & 70.83 & 67.32 & 53.75 & 77.82 & \textbf{68.15}\\
\midrule
SoScale & 13.65 & 52.71 & 82.18 & 70.89 & 66.06 & 52.39 & 77.95 & 67.03\\
MacroFit + SoScale & \textbf{13.38} & 53.71 & 81.96 & 71.31 & 66.46 & 51.88 & 77.31 & \textbf{67.10}\\
\bottomrule
\end{tabular}
\end{table}

Both combined configurations achieve lower PPL than
their standalone counterparts (Table~\ref{tab:gptqcombo}). The six-task mean
increases by 1.00 percentage point for GPTQ and
0.07 points for our SoScale-style variant.

These results demonstrate compatibility under the tested
configurations. Since both weight-factor selection and
activation quantization vary, isolating MacroFit's
contribution or testing for synergy requires a common activation
quantizer. Table~\ref{tab:main} uses this control for MBS and MacroFit.

\section{Evaluation Protocol Details}
\label{app:protocol}

Calibration texts come from the Pile validation split
(\texttt{mit-han-lab/pile-val-backup}).
For the evaluations in Table~\ref{tab:main}, MMLU-Pro
uses the task-defined 5-shot protocol. Qwen3-8B and
Gemma-4-12B use the first 50 questions per category
across 14 categories, for 700 questions total.
Qwen3.5-35B-A3B uses 10 questions per category, for
140 questions total.

Based on the scores in Table~\ref{tab:main}, MacroFit improves
the six-task mean over MBS by 0.49 percentage points on Qwen3-8B
and 0.59 on Gemma-4-12B. On Qwen3.5-35B-A3B, the reported
MMLU-Pro scores favor MacroFit by 4.28 percentage points.
MacroFit alone answered 15 items correctly and MBS alone
answered 9.

We score GSM8K using lm-eval's \texttt{flexible-extract}
filter. Qwen3-8B uses standard plain completion.
Gemma-4-12B is the pre-trained checkpoint
and has no chat template, so GSM8K is also evaluated
with plain 5-shot completion. For Qwen3.5-35B-A3B, plain completion
is sensitive to the prompt. We use lm-eval's chat template
with thinking disabled (\texttt{enable\_thinking=False})
and format few-shot examples as conversation turns.

Qwen3.5-35B-A3B retains BF16 router weights. Calibration replays
the top-$k$ expert indices and normalized routing weights from
the BF16 reference run. In end-to-end evaluation, each quantized
model computes routing from its own hidden states after upstream
quantization. Experts that
receive no calibration tokens fall back to the MBS
choice described in Section~\ref{sec:search_cost}. In the
reported dense-Hessian MoE calibration, all routed
experts received calibration tokens, so this fallback
was not triggered in the main Qwen3.5-35B-A3B MacroFit run.

\section{Kernel Latency and Calibration Cost}

We measure the latency of a single fused MLP projection during
prefill on MI355X (Table~\ref{tab:scaling_latency}). For each
layout, we divide its kernel latency by the MXFP4 baseline
latency at the same matrix dimensions. For end-to-end serving
(Table~\ref{tab:scaling_serving}), we hold vLLM scheduling,
concurrency and request lengths fixed and report percentage
changes in latency and throughput relative to MXFP4 RTN.

\begin{table}[htbp]
\centering
\small
\caption{Triton kernel latency on AMD Instinct MI355X for the
Qwen3-8B fused MLP projection (\texttt{gate\_up}), with
$N\times K=24576\times4096$ and $M=8192$ prefill tokens.
Relative latency is normalized to the MXFP4 baseline.}
\label{tab:scaling_latency}
\begin{tabular}{lrr}
\toprule
Scaling method & Latency ($\mu$s) & Relative latency\\
\midrule
MXFP4 baseline & 798.5 & $1.00\times$\\
Per-row        & 820.1 & $1.03\times$\\
256-column     & 967.7 & $1.21\times$\\
128-column     & 1157.1 & $1.45\times$\\
\bottomrule
\end{tabular}
\end{table}

\begin{table}[htbp]
\centering\footnotesize
\caption{Single-GPU calibration of Qwen3-8B on 128 Pile texts of
up to 512 tokens each. Storage is for the largest individual Hessian
tensor. Accumulation includes the calibration forward pass.
Totals use unrounded stage times and exclude model loading
and downstream evaluation.}
\label{tab:offlinecost}
\setlength{\tabcolsep}{3pt}
\begin{tabular}{@{}lrrrr@{}}
\toprule
Hessian & Largest $H$ & Accum. & Search & Total\\
 & (GiB) & (s) & (s) & (s)\\
\midrule
Diagonal & $<0.001$ & 258.2 & 3.4 & 261.6\\
Block 128 & 0.006 & 257.6 & 2.9 & 260.4\\
Dense & 0.562 & 268.9 & 16.0 & 284.9\\
\bottomrule
\end{tabular}
\end{table}

\end{document}